%% file: main.tex
\documentclass{article}
\usepackage[T1]{fontenc}
\usepackage{spconf,amsmath,amssymb,graphicx,booktabs,url}
\usepackage{tikz}
\usetikzlibrary{positioning,arrows.meta,calc}
\title{MELP: Multi-encoder fusion with linear projections for cross-lingual and gender-constrained face-voice association}

\name{Md. Nayeem, Md. Shakhoyat Rahman Shujon, Sheikh Md. Galib Mahim}
\address{Department of Computer Science and Engineering\\
Khulna University of Engineering \& Technology, Khulna, Bangladesh\\
nayeem.code@gmail.com, skt104.shujon@gmail.com, galibmahim01@gmail.com}

\begin{document}
\maketitle

\begin{abstract}
The \underline{\textbf{F}}ace-voice Association across \underline{\textbf{LA}}nguages and \underline{\textbf{G}}ender (FLAG) 2027 challenge tests whether face-voice association models rely on gender or language cues instead of speaker identity. Its test set has unseen speakers, an unheard language (Bengali), and gender-constrained trials. Our system, MELP (Multi-Encoder fusion with Linear Projections), projects complementary frozen face and voice embeddings into a shared 256-d space via two linear towers trained on public multilingual data. We train with a same-gender contrastive loss and batches of similar same-gender speakers to focus the model on speakers of the same gender. MELP reaches 13.82\% mean equal error rate (EER) on the official evaluation set (baseline 35.32\%) and ranks first. Our code and models are available at {\urlstyle{tt}\url{https://github.com/codernayeem/MELP}}.
\end{abstract}


\section{Introduction}\label{sec:intro}
Deep learning models can learn to associate faces and voices from audio-visual data~\cite{nagrani2018seeing,nawaz2019deep}. However, a model can still score well on non-identity cues: in a random negative pair, the face and voice differ in gender about half the time, and voice embeddings may capture features of the spoken language alongside speaker identity. Prior FAME challenges studied this language effect on MAV-Celeb~\cite{nawaz2021mavceleb} with unheard Urdu~\cite{saeed2024fame} and German~\cite{moscati2026fame}. FLAG 2027~\cite{moscati2026flag} uses an English-Bengali split and adds gender-constrained lists, where every negative pair comes from two speakers of the same gender.

Most existing methods train a fusion, projection, or single-branch network on fixed features from one face encoder and one voice encoder~\cite{saeed2022fop,saeed2023single,moscati2026maxsep,hannan2025rfop,hannan2025paeff,fang2025xmalign}. Top FAME systems improved on this by cleaning the audio with keynote-speaker diarization~\cite{tao2024mfvksd}, adjusting scores with age and gender agreement~\cite{tang2024robust}, combining frozen encoders with age-gender features~\cite{simic2025shared} (FAME 2026 winner), or adapting a foundation model on Arabic VoxBlink data~\cite{farhadipour2025towards}. We contribute: (i) multiple complementary frozen encoders fused by two linear towers, trained in minutes; (ii) hard batches of similar same-gender speakers with a same-gender contrastive loss term; and (iii) multilingual training data with related South Asian speakers while keeping Bengali unheard.

\section{Method}\label{sec:method}

\begin{figure*}[t]
\centering
\input{fig_system}
\caption{System overview: twelve frozen encoders (bar segments proportional to dimension), two linear 256-d towers trained with two contrastive views, and attribute-assisted scoring.}
\label{fig:method}
\end{figure*}
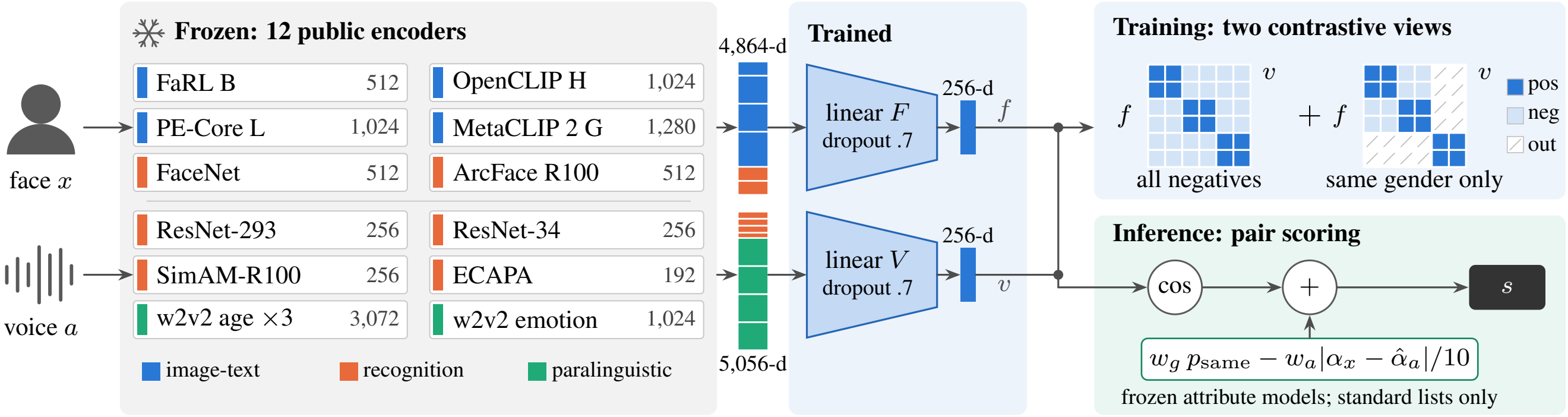

\textbf{Multi-encoder fusion and linear projections:} Face recognition models largely discard appearance cues such as age or build, partly audible in speech, which face-language and image-text models may retain. Each encoder output or wav2vec2 layer forms one block; we combine six face blocks across face recognition (FaceNet~\cite{schroff2015facenet}, ArcFace R100~\cite{deng2019arcface}), face-language (FaRL B/16~\cite{zheng2022farl}), and image-text models (OpenCLIP H/14~\cite{cherti2023openclip}, PE-Core L/14~\cite{bolya2025perception}, MetaCLIP~2 bigG/14~\cite{chuang2025metaclip2}). For speech, we combine eight blocks: four speaker encoders (WeSpeaker ResNet-293 and ResNet-34~\cite{wang2023wespeaker}, VoxBlink2 SimAM-ResNet-100~\cite{lin2024voxblink2}, ECAPA-TDNN~\cite{desplanques2020ecapa}) and four paralinguistic wav2vec2 layers (layers 6, 12, and 18 of age-gender~\cite{burkhardt2023agegender} and layer 6 of emotion~\cite{wagner2023emotion}; Fig.~\ref{fig:method}). ArcFace encodes aligned 112$\times$112 faces with flip averaging while the other visual models take loose crops; speaker encoders embed voiced speech whole up to 6\,s and average 3\,s windows (1.5\,s hop) beyond; wav2vec2 features are time-averaged.

Each block is L2-normalized, centered by its training mean, re-normalized, and scaled by $1/\sqrt{k}$ ($k=6$ face, $k=8$ voice) into unit-norm 4,864\mbox{-d} face and 5,056\mbox{-d} voice vectors, giving equal block weight. Two projection towers $f$ and $v$ apply input dropout ($p=0.7$), a linear map to 256 dimensions, and L2-normalization (2.5\,M trainable parameters).

\textbf{Same-gender contrastive training:} We train both towers with a multi-positive supervised contrastive loss~\cite{khosla2020supcon}:
\begin{equation}
\mathcal{L}_{N} = -\frac{1}{B}\sum_{i=1}^{B} \frac{1}{|P(i)|}\sum_{j\in P(i)}
\log \frac{e^{f_i^\top v_j/\tau}}{\sum_{l\in N(i)} e^{f_i^\top v_l/\tau}},
\label{eq:loss}
\end{equation}
where $B$ is batch size, $P(i)$ the set of voices matching face $f_i$, $N(i)$ the set of comparison voices, and $\tau=0.05$; the symmetric voice-to-face term is averaged in. $\mathcal{L}_{\text{all}}$ and $\mathcal{L}_{\text{same}}$ take all or only same-gender batch voices as $N(i)$; their sum discourages trivial gender separation and targets intra-gender ranking.

Standard batches hold 512 pairs of 512 distinct identities. In 35\% of updates, hard same-gender batches sample an anchor identity and its 63 nearest same-gender neighbors (summed cosine of mean frozen FaceNet and WeSpeaker ResNet-293 embeddings), taking 8 pairs each for multiple positives and hard negatives.

\textbf{Attribute-assisted scoring:} On standard lists, cosine similarity is combined with fixed attribute cues:
\begin{equation}
s = \cos\!\big(f(x), v(a)\big) + w_g\, p_{\text{same}} - w_a\,|\alpha_x - \hat{\alpha}_a|/10,
\label{eq:score}
\end{equation}
where $p_{\text{same}} = p_x p_a + (1-p_x)(1-p_a)$ is predicted gender agreement from male probabilities $p_x, p_a$, and $\alpha_x, \hat{\alpha}_a$ are predicted face and voice ages in years. MiVOLO~v2~\cite{kuprashevich2023mivolo,kuprashevich2024beyond} and age-gender wav2vec2~\cite{burkhardt2023agegender} supply attributes, with voice age linearly calibrated to the face scale on training speakers. We set $w_g=0.06$, $w_a=0.01$ (0 on gender-constrained lists, where face and voice always share one gender).

\section{Experimental Setup}\label{sec:setup}
\begin{table}[t]
\caption{Training data (unique files after filtering).}
\label{tab:data}
\centering
\setlength{\tabcolsep}{3pt}
\footnotesize
\begin{tabular}{lrrrr}
\toprule
Source & Ids & Faces & En voices & Non-En \\
\midrule
FLAG train & 70 & 6,041 & 4,029 & 0 \\
MAV-Celeb v1--v3~\cite{nawaz2021mavceleb} & 198 & 128,964 & 19,667 & 21,396 \\
VoxCeleb1/2 test~\cite{nagrani2017voxceleb,chung2018voxceleb2} & 158 & 39,853 & 36,950 & 2,901 \\
VoxCeleb2 dev~\cite{chung2018voxceleb2} & 5,988 & 492,650 & 66,529 & 426,117 \\
VoxBlink2 subset~\cite{lin2024voxblink2} & 9,019 & 32,569 & 0 & 32,326 \\
\midrule
Total & 15,433 & 700,077 & 127,175 & 482,740 \\
\bottomrule
\end{tabular}
\end{table}

\textbf{Training data:} Besides 70 English FLAG identities (organizer gender labels), we use Table~\ref{tab:data}'s public data: MAV-Celeb v1--v3 (English, Urdu, Hindi, German), VoxCeleb1/2 test, all non-English and 10\% of English VoxCeleb2 dev clips, and non-English VoxBlink2 segments (79\% of voice clips non-English). We remove all 1,321 external clips that VoxLingua107~\cite{valk2021voxlingua107} labels as Bengali, keeping it unheard. Speakers of 12 South Asian languages (e.g., Hindi, Tamil, Nepali) in VoxCeleb2 dev and VoxBlink2 form two dedicated sampling groups; external identities are labeled male when mean predicted $P(\text{male})\geq 0.5$.

\textbf{Training:} AdamW~\cite{loshchilov2019adamw} (weight decay $10^{-4}$, learning rate $10^{-3}$ after 200 warm-up steps) runs 1,000 updates in 15\,min on one RTX 4070 (12\,GB).

\textbf{Validation:} We hold out 502 gender-stratified identities and evaluate on 240 challenge-style lists covering both tracks and non-Bengali languages (200 trials each), reaching 11.12\% mean EER over three seeds (std.\ 0.17): 8.85\% on standard and 13.39\% on gender-constrained lists.

\section{Results and Discussion}\label{sec:results}

\begin{table}[t]
\caption{Official evaluation EER (\%); trials in parentheses.}
\label{tab:eval}
\centering
\setlength{\tabcolsep}{3.5pt}
\footnotesize
\begin{tabular}{lccccc}
\toprule
 & \multicolumn{2}{c}{Standard} & \multicolumn{2}{c}{Gender-constrained} & \\
 & English & Bengali & English & Bengali & Mean \\
 & (392) & (802) & (416) & (716) & \\
\midrule
FOP~\cite{moscati2026flag} & 29.10 & 32.90 & 39.40 & 39.90 & 35.32 \\
MELP (ours) & \textbf{10.20} & \textbf{11.47} & \textbf{14.90} & \textbf{18.72} & \textbf{13.82} \\
\bottomrule
\end{tabular}
\end{table}

MELP reaches a mean EER of 13.82\%, 61\% lower than the FOP baseline (35.32\%), and ranks first (Table~\ref{tab:eval}). Most remaining errors come from gender rather than language. Moving from English to unheard Bengali raises our EER by only 1.27 points on standard lists, compared with 3.80 for FOP. When all negatives have the same gender as the true speaker, however, our EER rises by 4.70 points in English and 7.25 in Bengali. Same-gender Bengali trials are therefore the hardest (18.72\%). Our hard batches and scoring rely on predicted gender, so closing this gap will likely need cues beyond \mbox{gender}.

\bibliographystyle{IEEEbib}
{\footnotesize\bibliography{refs}}

\end{document}

%% file: fig_system.tex
\begin{tikzpicture}[
  font=\footnotesize, >={Stealth[length=1.7mm]}, line cap=round,
  flow/.style={->, line width=0.6pt, black!70},
  ttl/.style={font=\footnotesize\bfseries, anchor=west, inner sep=0pt},
  op/.style={draw=black!65, circle, fill=white, inner sep=0pt, minimum size=0.6cm, line width=0.55pt}]
\definecolor{cimg}{RGB}{42,120,214}
\definecolor{crec}{RGB}{232,105,58}
\definecolor{cpar}{RGB}{31,170,120}
\def\yf{3.8} \def\yv{2.16} \def\yi{2.02}
\newcommand{\chip}[5]{%
  \draw[fill=white, draw=gray!45, line width=0.35pt, rounded corners=1pt] (#1,{#2-0.21}) rectangle ({#1+3.05},{#2+0.21});
  \fill[#3] ({#1+0.04},{#2-0.17}) rectangle ({#1+0.15},{#2+0.17});
  \node[anchor=west, inner sep=0pt] at ({#1+0.25},#2) {#4};
  \node[anchor=east, inner sep=0pt, font=\scriptsize, gray!50!black] at ({#1+2.97},#2) {#5};}
\newcommand{\seg}[4]{%
  \draw[fill=#4, draw=white, line width=0.5pt] ({#1-0.17},#2) rectangle ({#1+0.17},{#2+#3});}
\newcommand{\snow}[2]{\foreach \a in {0,60,...,300} {
  \draw[line width=0.6pt, black!65] (#1,#2) -- ++(\a:0.17);
  \draw[line width=0.5pt, black!65] ($(#1,#2)+(\a:0.1)$) -- ++(\a+40:0.06);
  \draw[line width=0.5pt, black!65] ($(#1,#2)+(\a:0.1)$) -- ++(\a-40:0.06);}}
\newcommand{\trap}[3]{%
  \draw[fill=cimg!28, draw=cimg!85!black, line width=0.6pt] (#1,{#2-0.7}) -- ({#1+1.45},{#2-0.36}) -- ({#1+1.45},{#2+0.36}) -- (#1,{#2+0.7}) -- cycle;
  \node[align=center, inner sep=0pt] at ({#1+0.68},#2) {#3};}
\newcommand{\mat}[3]{%
  \foreach \i in {0,...,5} {\foreach \j in {0,...,5} {
    \pgfmathtruncatemacro\ii{int(\i/2)} \pgfmathtruncatemacro\jj{int(\j/2)}
    \pgfmathtruncatemacro\gi{\ii==2} \pgfmathtruncatemacro\gj{\jj==2}
    \pgfmathtruncatemacro\out{(#3==1)*(\gi!=\gj)}
    \ifnum\ii=\jj \def\cc{cimg}\else\ifnum\out=1 \def\cc{white}\else\def\cc{cimg!20}\fi\fi
    \draw[fill=\cc, draw=white, line width=0.6pt] ({#1+\j*0.19},{#2-\i*0.19}) rectangle ++(0.19,-0.19);
    \ifnum\ii=\jj\else\ifnum\out=1
      \draw[gray!55, line width=0.3pt] ({#1+\j*0.19+0.035},{#2-\i*0.19-0.155}) -- ++(0.12,0.12);
    \fi\fi}}
  \node[anchor=east] at ({#1-0.05},{#2-0.57}) {$f$};
  \node[anchor=west] at ({#1+1.15},{#2-0.1}) {$v$};}
\fill[rounded corners=3pt, gray!10] (1.5,0.6) rectangle (8.15,5.2);
\fill[rounded corners=3pt, cimg!9] (8.95,0.6) rectangle (11.6,5.2);
\fill[rounded corners=3pt, cimg!8] (12.35,3.0) rectangle (17.6,5.2);
\fill[rounded corners=3pt, cpar!10] (12.35,0.6) rectangle (17.6,2.82);
\snow{1.82}{4.85}
\node[ttl] at (2.1,4.85) {Frozen: 12 public encoders};
\node[ttl] at (9.15,4.85) {Trained};
\node[ttl] at (12.55,4.9) {Training: two contrastive views};
\node[ttl] at (12.55,2.6) {Inference: pair scoring};
\fill[black!65] (0.62,{\yf+0.26}) circle (0.22);
\fill[black!65] (0.24,{\yf-0.3}) arc (180:0:0.38 and 0.34) -- cycle;
\node at (0.62,{\yf-0.58}) {face $x$};
\foreach \x/\h in {0.24/0.18,0.36/0.36,0.48/0.24,0.6/0.62,0.72/0.44,0.84/0.56,0.96/0.2}
  {\draw[line width=1.1pt, black!65] (\x,{\yv-\h/2}) -- (\x,{\yv+\h/2});}
\node at (0.62,{\yv-0.58}) {voice $a$};
\chip{1.65}{4.3}{cimg}{FaRL B}{512}               \chip{4.95}{4.3}{cimg}{OpenCLIP H}{1,024}
\chip{1.65}{3.8}{cimg}{PE-Core L}{1,024}          \chip{4.95}{3.8}{cimg}{MetaCLIP 2 G}{1,280}
\chip{1.65}{3.3}{crec}{FaceNet}{512}              \chip{4.95}{3.3}{crec}{ArcFace R100}{512}
\draw[gray!40, line width=0.4pt] (1.8,2.98) -- (7.85,2.98);
\chip{1.65}{2.66}{crec}{ResNet-293}{256}          \chip{4.95}{2.66}{crec}{ResNet-34}{256}
\chip{1.65}{2.16}{crec}{SimAM-R100}{256}          \chip{4.95}{2.16}{crec}{ECAPA}{192}
\chip{1.65}{1.66}{cpar}{w2v2 age $\times$3}{3,072} \chip{4.95}{1.66}{cpar}{w2v2 emotion}{1,024}
\foreach \c/\t/\x in {cimg/image-text/1.75, crec/recognition/3.95, cpar/paralinguistic/6.05}
  {\fill[\c] (\x,0.98) rectangle ++(0.2,0.2); \node[anchor=west, font=\scriptsize, inner sep=1pt] at (\x+0.22,1.08) {\t};}
\pgfmathsetmacro\uu{1.55/4864}
\def\bx{8.55} \def\fb{3.05} \def\vb{1.32}
\seg{\bx}{\fb}{512*\uu}{crec} \seg{\bx}{\fb+512*\uu}{512*\uu}{crec}
\seg{\bx}{\fb+1024*\uu}{1280*\uu}{cimg} \seg{\bx}{\fb+2304*\uu}{1024*\uu}{cimg}
\seg{\bx}{\fb+3328*\uu}{1024*\uu}{cimg} \seg{\bx}{\fb+4352*\uu}{512*\uu}{cimg}
\node[font=\scriptsize, anchor=south, inner sep=1.5pt] at (\bx,{\fb+4864*\uu}) {4,864-d};
\seg{\bx}{\vb}{1024*\uu}{cpar} \seg{\bx}{\vb+1024*\uu}{1024*\uu}{cpar}
\seg{\bx}{\vb+2048*\uu}{1024*\uu}{cpar} \seg{\bx}{\vb+3072*\uu}{1024*\uu}{cpar}
\seg{\bx}{\vb+4096*\uu}{192*\uu}{crec} \seg{\bx}{\vb+4288*\uu}{256*\uu}{crec}
\seg{\bx}{\vb+4544*\uu}{256*\uu}{crec} \seg{\bx}{\vb+4800*\uu}{256*\uu}{crec}
\node[font=\scriptsize, anchor=north, inner sep=1.5pt] at (\bx,\vb) {5,056-d};
\trap{9.15}{\yf}{linear $F$\\[-1pt]{\scriptsize dropout .7}}
\trap{9.15}{\yv}{linear $V$\\[-1pt]{\scriptsize dropout .7}}
\foreach \y in {\yf,\yv} {\fill[cimg] (10.86,{\y-0.3}) rectangle ++(0.17,0.6);}
\node[font=\scriptsize, anchor=south, inner sep=1.5pt] at (10.945,{\yf+0.3}) {256-d};
\node[font=\scriptsize, anchor=south, inner sep=1.5pt] at (10.945,{\yv+0.3}) {256-d};
\mat{12.95}{4.5}{0} \node at (13.52,3.2) {all negatives};
\node[font=\normalsize] at (14.75,3.93) {$+$};
\mat{15.35}{4.5}{1} \node at (15.92,3.2) {same gender only};
\foreach \c/\t/\y in {cimg/pos/4.25, cimg!20/neg/3.93, white/out/3.61}
  {\draw[fill=\c, draw=gray!50, line width=0.3pt] (16.95,{\y-0.09}) rectangle ++(0.18,0.18);
   \node[anchor=west, font=\scriptsize, inner sep=1pt] at (17.14,\y) {\t};}
\draw[gray!55, line width=0.3pt] (16.98,3.55) -- ++(0.12,0.12);
\node[op] (cos) at (13.25,\yi) {cos};
\node[op] (plus) at (14.75,\yi) {$+$};
\node[fill=black!80, text=white, rounded corners=2pt, minimum width=0.85cm, minimum height=0.5cm, inner sep=0pt] (s) at (16.95,\yi) {$s$};
\node[draw=cpar!80!black, fill=white, rounded corners=2pt, inner sep=2.5pt, line width=0.5pt] (cue) at (14.75,1.22)
  {$w_g\, p_{\mathrm{same}} - w_a|\alpha_x - \hat{\alpha}_a|/10$};
\node[font=\scriptsize, inner sep=0pt] at (14.75,0.78) {frozen attribute models; standard lists only};
\draw[flow] (1.1,\yf) -- (1.65,\yf);
\draw[flow] (1.1,\yv) -- (1.65,\yv);
\draw[flow] (8.15,\yf) -- (8.38,\yf);
\draw[flow] (8.15,\yv) -- (8.38,\yv);
\draw[flow] (8.72,\yf) -- (9.15,\yf);
\draw[flow] (8.72,\yv) -- (9.15,\yv);
\draw[flow] (10.6,\yf) -- (10.86,\yf);
\draw[flow] (10.6,\yv) -- (10.86,\yv);
\draw[line width=0.6pt, black!70] (11.03,\yf) -- (11.95,\yf) node[pos=0.35, above, inner sep=1.5pt] {$f$};
\draw[line width=0.6pt, black!70] (11.03,\yv) -- (11.95,\yv) node[pos=0.35, below, inner sep=1.5pt] {$v$};
\draw[line width=0.6pt, black!70] (11.95,\yf) -- (11.95,\yi);
\fill[black!70] (11.95,\yf) circle (0.055);
\fill[black!70] (11.95,\yv) circle (0.055);
\draw[flow] (11.95,\yf) -- (12.35,\yf);
\draw[flow] (11.95,\yi) -- (cos);
\draw[flow] (cos) -- (plus);
\draw[flow] (plus) -- (s);
\draw[flow] (cue) -- (plus);
\end{tikzpicture}